\documentclass[11pt,a4paper]{article}

\usepackage[english]{babel}
\usepackage[utf8]{inputenc}
\usepackage[T1]{fontenc}
\usepackage{lmodern}
\usepackage[margin=25mm]{geometry}
\usepackage{amsmath,amssymb,amsfonts}
\usepackage{algorithmic}
\usepackage{graphicx}
\usepackage{textcomp}
\usepackage{xcolor}
\usepackage{url}
\usepackage{cite}
\usepackage{authblk}
\usepackage{microtype}
\usepackage{tabularx,array}
\usepackage[font=small,labelfont=bf]{caption}
\usepackage[normalem]{ulem}
\usepackage[colorlinks=true,linkcolor=blue,citecolor=blue,urlcolor=blue]{hyperref}

\newcommand{\ma}[1]{{#1}}
\newcommand{\gs}[1]{{#1}}

\newcommand{\die}[1]{{#1}}

\begin{document}

\title{Myocardial Infarction Detection from Dual-View Echocardiographic Clips by Intermediate Fusion of Deep Convolutional Embeddings}
\author[1]{Diego Leandro Urturi}
\author[1]{Guido Sergio Sottile}
\author[1]{Gastón Contardi}
\author[2]{Ernesto Rafael Perez}
\author[1,2]{Emilio Angelina}
\author[1]{Maria Ines Pisarello}
\author[1,3,4]{Manuel Pulido}
\affil[1]{FaCENA, UNNE, Corrientes, Argentina}
\affil[2]{IQUIBA-NEA, UNNE--CONICET, Corrientes, Argentina}
\affil[3]{UMI-IFAECI/CNRS, Buenos Aires, Argentina}
\affil[4]{IMIT, CONICET, Corrientes, Argentina}
\affil[ ]{\footnotesize\texttt{diego.urturi@comunidad.unne.edu.ar};
\texttt{guido.sottile@comunidad.unne.edu.ar};
\texttt{gaston.contardi@comunidad.unne.edu.ar}}
\affil[ ]{\footnotesize\texttt{rafaelperez@conicet.gov.ar};
\texttt{emilio.angelina@exa.unne.edu.ar};
\texttt{mainespisarello@exa.unne.edu.ar};
\texttt{pulido@unne.edu.ar}}
\date{}
\maketitle

\begin{center}
    \vspace{-0.7em}
    {\small\bfseries Author's Accepted Manuscript}\\[0.35em]
    {\footnotesize Accepted for presentation at the 2026 IEEE Biennial Congress of Argentina
    (ARGENCON 2026), C\'ordoba, Argentina, November 11--13, 2026.}
\end{center}
\vspace{0.4em}

\begin{abstract}
Myocardial infarction (MI) can manifest as regional alterations in ventricular wall motion, \ma{that can be detected}  in echocardiographic videos. However, its identification depends on the specialist's experience, image quality, and the echocardiographic view under consideration. This work proposes a deep learning model for the binary detection of {MI} from two complementary apical views. The approach integrates apical four-chamber (A4C) and two-chamber (A2C) views, learning spatio-temporal representations directly from the video clips and combining them through an intermediate fusion strategy. Furthermore, the impact of different input time lengths is evaluated, considering clips of  \die{6, 8, 10,16 and 20 frames.} The model's performance is compared with works based on single-view 3D networks and multi-view methods \ma{relying on} manually designed motion features.\end{abstract}

\noindent\textbf{Keywords:} 
Echocardiography, myocardial infarction, Deep Learning, 3D CNN, Intermediate Fusion
\par\medskip
\section{Introduction}

Myocardial infarction (MI) is a condition associated with the interruption of blood flow towards the cardiac muscle, causing progressive damage to the tissue and making early detection crutial. One of the earliest and most relevant manifestations of MI is the regional alteration of ventricular wall motion, known as \textit{Regional Wall Motion Abnormality} (RWMA); the occurrence of MI is highly correlated with abnormal or absent contractility in specific segments of the left ventricular wall \cite{sanjeevi2023,degerli2024}, which can be \ma{identified} non-invasively \ma{using} echocardiography.

Echocardiography is widely used in clinical practice because allows non-invasive, accessible, and real-time evaluation of the heart. Echocardiographic videos capture the movement of the heart chambers and ventricular walls throughout the cardiac cycle. This temporal information is especially important for analyzing regional wall motion, since alterations associated with MI can manifest as subtle changes in the displacement and contraction of specific regions of the myocardium \cite{aristimuno2025ai_echo}. However, visual assesment depends on the specialist's experience, the acquisition quality, the inherent noise in the ultrasound image, and the echocardiographic view being analyzed. Thus, interobserver differences may exist, and  \ma{regional abnormalities} can be difficult to identify in low-quality images or in views where the affected region is not clearly visible \cite{sanjeevi2023,degerli2024}.

To assist with this task, different computational approaches based on image processing, machine learning, and deep learning have been developed. Some methods estimate ventricular wall motion through segmentation techniques, endocardial border tracking, or the extraction of displacement features, which are then used by machine learning classifiers. More recent approaches use three-dimensional convolutional networks capable of processing frame sequences and capturing spatiotemporal information directly from echocardiographic videos \cite{huang2020rwma,hamila2021,sanjeevi2023}.

However, an important limitation of several previous approaches is the use of a single echocardiographic view, mainly the apical four-chamber view (A4C). Because different views provide complementary information about ventricular wall motion, a single  view may provide an incomplete characterization of regional abnormalities. For this reason, integrating information from multiple views can provide a more complete description of ventricular motion and improve the robustness of the detection technique \cite{degerli2024}.

This work proposes a deep learning model for the binary detection of myocardial infarction from dual-view echocardiographic clips. The approach integrates the apical four-chamber (A4C) and two-chamber (A2C) views, incorporating spatial and temporal information from both views through an intermediate fusion strategy. In this way, the model aims to perform end-to-end inference from the patient's echocardiographic clips to the final prediction, avoiding dependence on hand-crafted motion features.


\section{Related Work}

Early approaches to automated MI detection relied on explicit estimation of left ventricular (LV) wall motion through image processing and traditional machine learning techniques. Degerli et al. proposed Active Polynomials (APs) to track the endocardial boundary of the left ventricle across the cardiac cycle, computing displacement curves for each myocardial segment, which are normalized and fed into machine learning (ML) classifiers for binary MI detection \cite{kiranyaz2020activepoly,degerli2024}. In a related work, the same authors replaced the APs with automatic segmentation by a U-Net model, however, the aproach still requires explicit feature engineering from the predicted segments prior to ML classification \cite{degerli2021}.

To avoid dependence on hand-crafted motion features, subsequent works adopted deep learning approaches that learn representations directly from echocardiographic data. Early methods operated on individual frames, relying on manually identified end-diastole and end-systole reference frames to capture wall motion indirectly \cite{kusunose2020}, therefore neglecting the temporal dynamics inherent to echocardiographic videos. 

Omar et al. \cite{omar2018} addressed this limitation by processing full video clips through a hierarchical slow-fusion scheme that progressively aggregates spatial features across time using two-dimensional convolutions (2D CNN), though this strategy does not fully exploit the joint spatiotemporal structure of the cardiac cycle. Three-dimensional convolutional networks offer a more principled solution by learning spatiotemporal features jointly within a single architecture. Huang et al. \cite{huang2020rwma} combined automatic view selection, U-Net-based LV segmentation, and a DenseNet 3D classifier, achieving an AUROC of 0.891, but the pipeline retains an explicit segmentation dependency and was validated on a private large-scale dataset. Hamila et al. proposed a pipeline combining a 2D CNN for LV segmentation with a 3D CNN for MI detection using temporal sliding windows, achieving competitive performance but retaining an explicit segmentation dependency similar to Huang et al. \cite{hamila2021}.

Sanjeevi et al. proposed EC3D-Net, which performs binary regional wall motion abnormality classification directly from raw clips without any segmentation stage, achieving an F1-score of 0.82 at 15 fps \cite{sanjeevi2023}. However, all of these approaches are restricted to a single echocardiographic view, which may result in missed detections when the affected myocardial segments are not visible from that particular view\cite{kusunose2020,omar2018,huang2020rwma,hamila2021,sanjeevi2023}.

To address this limitation, several works have proposed integrating information from multiple echocardiographic views, introducing the problem of view fusion alongside temporal modeling. Degerli et al. extended their APs-based framework to multi-view echocardiography by concatenating the displacement feature vectors extracted independently from A4C and A2C views, enabling analysis of 12 myocardial segments across both projections. This late fusion strategy achieved 90.91\% sensitivity and 86.36\% precision for MI detection \cite{degerli2024}. As part of this work, the authors released the HMC-QU benchmark dataset, comprising 260 echocardiographic videos from 130 patients with A4C and A2C views, which has become the standard public benchmark for multi-view MI detection and is adopted in the present work. While effective, this approach inherits the limitations of the APs framework, requiring explicit segmentation and hand-crafted feature extraction from each view independently before fusion.

Adalioglu et al. \cite{adalioglu2023safnet} proposed a self-attention fusion network that integrates A4C and A2C views for MI detection without explicit motion estimation. The model extracts the first, middle, and last frames of the cardiac cycle from each view, and applies three pretrained 2D CNNs (DenseNet-121, ResNet-50, Inception-v3) to obtain high-dimensional feature embeddings. The embeddings from both views are then fused through a self-attention mechanism that learns inter-view dependencies, followed by dense layers for binary classification. Although the self-attention fusion  network learns the view fusion mechanism from data, it relies on a reduced set of reference frames rather than exploiting the full temporal sequence of the cardiac cycle \cite{adalioglu2023safnet}.

The present work proposes an end-to-end approach that combines spatiotemporal feature extraction from full cardiac cycle clips with intermediate fusion of view-specific embeddings from A4C and A2C views, without requiring segmentation, explicit motion estimation, or reference frame selection.

\section{Methodology}


\begin{figure}[htbp]
\centering
\includegraphics[width=1\textwidth]{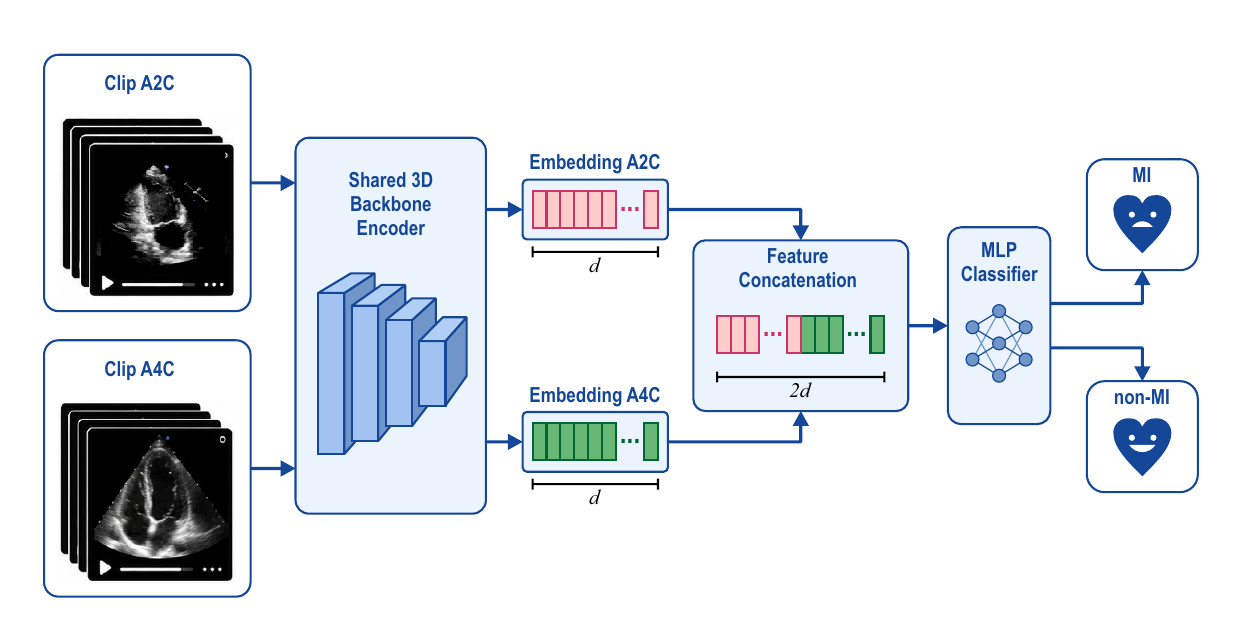}
\caption{Proposed dual-view architecture with intermediate fusion of spatiotemporal embeddings from A2C and A4C clips.}
\label{fig:arquitectura_dual_view}
\end{figure}

The proposed model performs binary MI classification at the patient level from two echocardiographic clips, corresponding to the apical two-chamber (A2C) and apical four-chamber (A4C) views, as illustrated in Fig.~\ref{fig:arquitectura_dual_view}. Each clip is represented as a tensor $\mathbf{X}_v \in \mathbb{R}^{C \times T \times H \times W}$, where $C=1$ is the number of channels (grayscale), $T$ is the number of input frames, and $H, W$ is the height and width resolution in pixels.

Each clip is processed by a shared 3D spatiotemporal backbone $f_{\theta}$ based on the R3D-18 architecture from the VideoResNet family \cite{tran2018closer,torchvision_r3d}, producing a view-specific embedding $\mathbf{z}_v \in \mathbb{R}^{d}$:
\begin{equation}
    \mathbf{z}_{v} = f_{\theta}(\mathbf{X}_v), 
    \quad v \in \{\text{A2C}, \text{A4C}\}.
\end{equation}
The R3D-18 backbone was initialized with weights pretrained on Kinetics-400\cite{kay2017kinetics}. Since the original model expects three-channel RGB inputs, the first 3D convolutional layer was adapted to single-channel grayscale input by averaging the pretrained weights across the three input channels. The final fully connected layer was replaced by an identity mapping so that $f_{\theta}$ operates as a spatiotemporal feature extractor. A shared backbone was used across both branches ($\theta_{\text{A2C}} = \theta_{\text{A4C}} = \theta$), reducing the number of trainable parameters and encouraging a common representation of cardiac dynamics across echocardiographic views.

The embeddings from both views are integrated by intermediate fusion through concatenation:
\begin{equation}
    \mathbf{z}_{\text{fus}} = 
    \bigl[\,\mathbf{z}_{\text{A2C}} \;\|\; \mathbf{z}_{\text{A4C}}\,\bigr] 
    \in \mathbb{R}^{2d}.
\end{equation}
The fused representation is passed through an MLP classifier consisting of three fully connected layers with ReLU activations and dropout regularization. The hidden dimensions of the classifier were set to 512 and 256, with a dropout 
rate of 0.50. The final layer produces a single logit $\hat{l} \in \mathbb{R}$, which is passed through a sigmoid function to obtain the predicted probability of MI:
\begin{equation}
    \hat{y} = \sigma(\hat{l}) = 
    \sigma\!\left(\mathrm{MLP}(\mathbf{z}_{\text{fus}})\right).
\end{equation}

\section{Experimental Details}
\subsection{Dataset}

The HMC-QU dataset \cite{hmcqu_kaggle}, publicly available on Kaggle, was used in this work for myocardial infarction detection from two-dimensional echocardiography \die{exclusively for academic, non-commercial research purposes. The original data collection received institutional ethics approval in February 2019.} The complete collection comprises 322 echocardiographic recordings across the apical four-chamber (A4C) and two-chamber (A2C) views: 162 A4C recordings (93 MI, 69 non-MI) and 160 A2C recordings (80 MI, 80 non-MI).

The dataset provides segment-level annotations of regional wall motion abnormalities  for specific myocardial segments according to the standardized left ventricular segmentation model \cite{cerqueira2002segments} and the echocardiographic view: segments 1, 4, 7, 10, 13, and 15 for the A2C view, and segments 3, 6, 9, 12, 14, and 16 for the A4C view. The binary MI/non-MI label at the patient level is derived from these annotations: a patient is classified as MI if  regional wall motion abnormality  is present in at least one of the annotated segments,  and as non-MI otherwise \cite{degerli2024}.

Although segment annotations are not directly  used in the classification task, they were  retained as metadata to stratify the cross-validation folds, ensuring balanced representation of affected myocardial segments across partitions.

Since the proposed model requires the simultaneous availability of both A4C and A2C views, the experiments were conducted on the paired multi-view subset. Segmental annotations are associated with different myocardial segments depending on the echocardiographic view. 
In the exploratory analysis of the metadata, the A2C views contained 160 patients with complete segment availability, while the corresponding A4C views contained 162 patients. After combining both views and requiring the availability of all 12 segments, the final paired subset is composed by 160 patients: 103 MI and 57 non-MI.


\subsection{Cross-Validation Protocol}

\ma{Given the limited dataset size, 5-fold cross-validation was employed  for model evaluation at the patient level to make efficient use of the available data and obtain a more robust estimate of model generalization performance.}   To prevent data leakage, all recordings belonging to the same patient were assigned to the same fold, ensuring strict separation between partitions. Fold construction was stratified by both the MI/non-MI label and the distribution of affected myocardial segments, so that each fold retained positive and negative cases for the different segments available in the dataset. This dual stratification criterion ensured both patient-level separation and adequate segment coverage across all partitions. At each iteration, one fold was held out as the independent test set. The remaining four folds were then further divided \ma{at a patient level} into training and validation subsets, with 80\% of this pool used for training and 20\% used for validation.

\subsection{Clip Generation and Preprocessing}

Echocardiographic recordings in the HMC-QU dataset provide cardiac cycle frames for each patient and view, stored in HDF5 format. Each clip corresponds to a complete cardiac cycle (from end-diastole through systole back to end-diastole) acquired at 25 frames per second, resulting in clips of variable length across patients.  \ma{For each patient, the available A2C and A4C views were represented by their corresponding video clips, while a binary mask $\mathbf{m} = (m_{\mathrm{A2C}}, m_{\mathrm{A4C}})$ indicated the availability of each view, with $m_v \in {0,1}$ for each view $v$.}

To obtain fixed-length input clips while preserving the full temporal structure of the cardiac cycle, $T$ frames are selected from each clip by sampling indices at uniform intervals across the full temporal range, following the temporal segment network paradigm \cite{wang2016tsn}. This resampling is performed independently for each view, ensuring that each sampled clip covers the complete cardiac cycle regardless of differences in the original recording length between views. The impact of temporal resolution was evaluated considering $T \in \{6, 8, 10, 16, 20\}$ frames.

In terms of the spatial resolution, each frame was resized to $224 \times 224$ pixels using zero-padding to preserve the original aspect ratio, and pixel intensities were normalized to the range $[0,1]$. After preprocessing, each sampled clip was represented as a tensor of shape $[C,T,H,W]$, where $C=1$ denotes the grayscale channel, $T$ the selected number of sampled frames, and $H=W=224$ the spatial resolution. Consequently, each dataset sample contains two input tensors, corresponding to the A2C and A4C views, \ma{and a binary availability mask indicating which of the two views are present.}

\subsection{Data Augmentation}

To improve model generalization and reduce overfitting, data augmentation was applied during training. The transformations included random rotations of up to $20^\circ$, translations of up to 8\% of the image size, and scale variations of approximately $\pm 8\%$. Additionally, intensity modifications were applied through brightness ($\pm 0.08$), contrast ($\pm 0.10$), gamma correction in the range $[0.95, 1.05]$, and low-magnitude Gaussian noise.

Since the model input consists of video clips, geometric and intensity transformations were applied consistently across all frames of each clip, preserving the temporal coherence of the sequence. Augmentations were used exclusively on the training set, \ma{while the validation sets were used without any data augmentation}.



\subsection{Training}

The models were trained for a binary classification task at the patient level. The network produces a single \textit{logit} per sample, associated with the MI class. 
 The model is trained by minimizing a weighted binary cross-entropy loss to account for the class imbalance between MI and non-MI samples. The loss for a single sample is:
\begin{equation}
    \mathcal{L} = 
    -\,w_+\, y\log\hat{y} 
    -\,w_-\,(1-y)\log(1-\hat{y}),
\end{equation}
where $w_+$ and $w_-$ are the weights assigned to the MI and non-MI classes, respectively.

Training was performed using the Adam optimizer and a cosine learning-rate scheduler. Early stopping was applied with a patience of 20 epochs, retaining the best \textit{checkpoint} according to a composite metric computed on the validation set of the active fold.

\ma{The composite validation metric seeks to obtain a model that is balanced across different classification metrics, including sensitivity, specificity, precision, F1-score, F2-score, accuracy, ROC-AUC, and PR-AUC. To combine them we define a radar area score in which each metric is normalized to the range $[0,1]$ and used as radii of a regular polygon in a radar plot. The area of the resulting polygon was then computed using the shoelace formula and normalized by the maximum possible area, corresponding to the ideal case in which all metrics are equal to 1. }


The $i$-th metric defines an edge of the polygon located at 
%
\ma{where $m_i$ is the normalized metric.} The polygon area is therefore computed as
\begin{equation}
    A = \frac{1}{2}
    \left|
    \sum_{i=1}^{n} x_i y_{i+1} - y_i x_{i+1}
    \right|,
\end{equation}
\ma{where $n=8$. Finally, the score used for early stopping is} %
\begin{equation}
    S_{\text{radar}} = \frac{A}{A_{\max}},
\end{equation}
\ma{where $A_{\max}$ is the area  of the polygon when all metrics are equal to 1, i.e. $m_i=1$. Thus, the best model is not obtained based on a single isolated metric, but rather by favoring parameters with a balanced overall performance.} 

Different configurations were trained by varying the temporal input length and batch size. In particular, clips of \die{6, 8, 10,16 and 20 frames.} were evaluated, using a pretrained R3D-18 backbone from the VideoResNet family as the spatiotemporal feature extractor. For each configuration, the best model was selected according to the validation radar area score, \ma{i.e. maximum $S_{\text{radar}}$}. The resulting models were then compared using the evaluation metrics obtained across the five cross-validation folds.

\subsection{Evaluation metrics}

Performance is evaluated as a binary  classification task (MI vs non-MI) at the patient level. \ma{The model's output logit is transformed using the sigmoid function to obtain the predicted probability of MI. A decision threshold of 0.5 is then applied to assign class labels for the computation of classification metrics.}


Metrics derived from the confusion matrix were reported, including sensitivity, specificity, precision, F1-score, F2-score, and accuracy. In addition, probability-based metrics were computed, including the area under the receiver operating characteristic curve (ROC-AUC) and the area under the precision-recall curve (PR-AUC). These metrics allow evaluation of both the overall performance of the classifier and its behavior under class imbalance.

The final results were obtained by aggregating performance across the five outer cross-validation folds. In each iteration, one fold was used as the test set, while the remaining four folds were used for training and internal validation. Therefore, each patient was evaluated exactly once as part of the test set, and the reported performance summarizes the variability observed across partitions.

\section{Results}

\subsection{Analysis of the Proposed Model}

First, the performance of the proposed model was evaluated using different temporal input lengths. To this end, R3D-18-based configurations were trained with clips of 6, 8, 10, 16, and 20 frames, using external 5-fold cross-validation at the patient level. In all cases, the best model was selected according to the radar area computed on the internal validation set, aiming to prioritize a balanced performance across sensitivity, specificity, precision, F1-score, accuracy, and ranking-based metrics. Table~\ref{tab:best_area_models} presents, for each temporal length, the configuration selected according to the highest average radar area.

\begin{table}[htbp]
\caption{Average performance of the best configurations selected according to radar area. Values are reported as mean $\pm$ standard deviation across the 5 external test folds.}
\label{tab:best_area_models}
\centering
\small
\setlength{\tabcolsep}{3pt}
\begin{tabular*}{\linewidth}{@{\extracolsep{\fill}}lcccccc@{}}
\hline
Frames & Area & Sens. & Spec. & Prec. & F1 & F2 \\
\hline
6 & 0.637 $\pm$ 0.074 & 80.5 $\pm$ 16.5 & 66.8 $\pm$ 15.7 & 82.1 $\pm$ 4.5 & 80.3 $\pm$ 7.4 & 80.2 $\pm$ 12.7 \\
8 & 0.679 $\pm$ 0.067 & 87.4 $\pm$ 10.4 & 64.7 $\pm$ 18.2 & 82.6 $\pm$ 5.7 & 84.4 $\pm$ 3.9 & 86.1 $\pm$ 7.4 \\
10 & 0.650 $\pm$ 0.052 & 85.4 $\pm$ 18.1 & 63.0 $\pm$ 22.2 & 82.3 $\pm$ 7.4 & 82.3 $\pm$ 6.4 & 83.8 $\pm$ 13.3 \\
16 & 0.698 $\pm$ 0.056 & 86.1 $\pm$ 13.5 & 72.3 $\pm$ 12.0 & 85.5 $\pm$ 4.8 & 85.1 $\pm$ 5.8 & 85.6 $\pm$ 10.5 \\
20 & 0.672 $\pm$ 0.047 & 87.4 $\pm$ 8.8 & 66.7 $\pm$ 9.5 & 82.8 $\pm$ 3.1 & 84.7 $\pm$ 3.6 & 86.2 $\pm$ 6.5 \\
\hline
\end{tabular*}
\par\medskip
\begin{tabular}{@{}lccc@{}}
\hline
Frames & Acc. & ROC-AUC & PR-AUC \\
\hline
6 & 75.6 $\pm$ 6.4 & 84.3 $\pm$ 5.8 & 88.9 $\pm$ 8.1 \\
8 & 79.5 $\pm$ 4.1 & 85.2 $\pm$ 5.6 & 89.1 $\pm$ 7.8 \\
10 & 77.5 $\pm$ 4.8 & 82.0 $\pm$ 6.2 & 89.3 $\pm$ 4.6 \\
16 & 81.2 $\pm$ 5.4 & 83.5 $\pm$ 2.4 & 89.4 $\pm$ 5.7 \\
20 & 80.0 $\pm$ 3.4 & 81.3 $\pm$ 4.7 & 86.6 $\pm$ 5.7 \\
\hline
\end{tabular}
\par\smallskip
{\footnotesize All configurations use R3D-18 and the Radar validation monitor.}
\end{table}

Based on the results shown in Table~\ref{tab:best_area_models}, the temporal input length had an impact on model performance, although the improvement was not monotonic as the number of frames increased. The best overall configuration corresponded to R3D-18 with 16 frames, achieving the highest average radar area, with $0.698 \pm 0.056$. This configuration also obtained the highest average F1-score, with $85.1 \pm 5.8$\%, together with the highest specificity, $72.3 \pm 12.0$\%, the highest precision, $85.5 \pm 4.8$\%, the highest accuracy, $81.2 \pm 5.4$\%, and the highest PR-AUC, $89.4 \pm 5.7$\%.

The configurations using 8 and 20 frames also showed competitive performance. In particular, the 20-frame model achieved an F1-score of $84.7 \pm 3.6$\% and the highest F2-score, $86.2 \pm 6.5$\%, while the 8-frame model obtained an F1-score of $84.4 \pm 3.9$\% and the highest ROC-AUC, $85.2 \pm 5.6$\%. However, both configurations showed lower average specificity than the 16-frame model. Conversely, the use of 6 frames resulted in the lowest average F1-score in the comparison, $80.3 \pm 7.4$\%, suggesting that an excessively short temporal window may limit the dynamic information available for classification.

Overall, these results indicate that incorporating temporal information from the cardiac cycle is relevant for myocardial infarction detection from echocardiographic clips. Nevertheless, increasing the number of frames did not lead to a systematic improvement. The 16-frame configuration showed the best overall balance among sensitivity, specificity, precision, and F1-score, and was therefore considered the most robust alternative among the evaluated temporal input lengths.

\die{
Alternative fusion strategies, including bidirectional
Multi-Head Cross-Attention between A2C and A4C features,
were also evaluated. The best attention-based model
achieved a radar area of $0.695 \pm 0.099$, compared
with $0.698 \pm 0.056$ for the proposed concatenation-based
model. Since attention did not yield consistent overall
improvements despite its greater complexity, the simpler
fusion strategy was retained.
}

\subsection{Comparison with Previous Works}

The best proposed model was compared with previous multi-view works related to myocardial infarction detection on HMC-QU and HMC-QU-TAU. The comparison includes the approach by Degerli et al. \cite{degerli2024}, based on the explicit estimation of ventricular wall motion using \textit{Active Polynomials} and traditional classifiers, as well as SAF-Net, a self-attention-based fusion network that uses reference frames extracted from the A2C and A4C views.
\begin{table}[!t]
\caption{\die{Contextual comparison with previous multi-view approaches on HMC-QU/HMC-QU-TAU.}}
\label{tab:comparacion_multivista_ext}
\centering
\scriptsize

\setlength{\tabcolsep}{3pt}
\begin{tabularx}{\linewidth}{@{}>{\raggedright\arraybackslash}X>{\raggedright\arraybackslash}p{2.65cm}ccccc@{}}
\hline
Method & Input & Sens. & Spec. & Prec. & F1 & Acc. \\
\hline

Degerli et al. Multi-view$^\star$ RF \cite{degerli2024}
& Segmental displacements
& 87.50 & 61.90 & 82.80 & 85.08 & 79.23 \\

Degerli et al. Multi-view RF \cite{degerli2024}
& Segmental displacements
& 86.36 & 71.43 & 86.36 & 86.36 & \die{\textbf{81.54}} \\

Degerli et al. Multi-view k-NN \cite{degerli2024}
& Segmental displacements
& \die{\textbf{89.77}} & 64.29 & 84.04 & \die{\textbf{86.81}} & \die{\textbf{81.54}} \\

Adalioglu et al. SAF-Net \cite{adalioglu2023safnet}
& Reference frames + self-attention
& 77.64 & \die{\textbf{79.00}} & \die{\textbf{88.26}} & 81.57 & 78.13 \\

Proposed: R3D-18, 16 frames
& A2C+A4C clips
& 86.10 & 72.30 & 85.50 & 85.10 & 81.20 \\

\hline
\end{tabularx}
\vspace{1mm}
\parbox{\linewidth}{\raggedright\footnotesize
\die{\textit{Note:} Published results are provided for contextual comparison only, as identical patient subsets, data partitions, preprocessing procedures, and evaluation protocols could not be verified.}
}

\end{table}

As shown in Table~\ref{tab:comparacion_multivista_ext}, the proposed model achieved competitive performance compared with previous multi-view approaches. Although it did not obtain the best absolute value across all metrics, its results were very close to those achieved by the segmental displacement-based methods proposed by Degerli et al. \cite{degerli2024}. In particular, the F1-score of the proposed model was 85.10\%, which is practically equivalent to the 85.08\% reported by the Multi-view$^\star$ RF variant of Degerli et al., and close to the Multi-view RF and k-NN variants, which reached 86.36\% and 86.81\%, respectively. Similarly, the accuracy of the proposed model was 81.20\%, only slightly below the best value reported in the comparison, 81.54\%.

In terms of sensitivity, the proposed model achieved 86.10\%, a value comparable to the Multi-view RF variant of Degerli et al. (86.36\%), although lower than the maximum value obtained by k-NN, 89.77\%. On the other hand, the specificity of the proposed model was 72.30\%, \die{numerically exceeding} the Multi-view$^\star$ RF and k-NN variants of Degerli et al., while remaining below SAF-Net, which achieved the highest specificity with 79.00\% \cite{adalioglu2023safnet}. Precision was also competitive, reaching 85.50\%, close to the Multi-view RF variant of Degerli et al. (86.36\%) and higher than the k-NN variant, although lower than the value reported by SAF-Net \cite{degerli2024}.

These results suggest that direct learning from A2C and A4C echocardiographic clips can capture useful spatio-temporal information for binary myocardial infarction detection. The main advantage of the proposed approach is that it operates on echocardiographic clips with minimal preprocessing, incorporating both views into the model in an almost raw form. Unlike approaches based on segmental displacements, it does not require an explicit endocardial border tracking stage or the manual estimation of ventricular wall motion descriptors. Moreover, unlike methods based on reference frames, the proposed model processes a complete temporal window, allowing the network to directly learn spatio-temporal patterns associated with wall motion abnormalities.

\die{Overall, the proposed model achieved performance within the range reported by previous multi-view approaches, while avoiding explicit motion estimation and handcrafted feature extraction. However, differences in patient subsets, fold assignments, preprocessing, and evaluation protocols prevent strictly controlled comparisons. Therefore, these results should be interpreted as contextual evidence of competitive performance rather than proof of superiority over previous methods.}

\subsection{Computational Efficiency}

\die{Inference performance was evaluated on an NVIDIA RTX 3090 using FP32 precision and a batch size of one patient. Across five checkpoints, the model achieved a mean latency of $28.60 \pm 0.11$ ms and a peak PyTorch GPU memory allocation of $396.26 \pm 0.17$ MiB. These measurements exclude data loading and preprocessing. The proposed system is intended for offline analysis of previously acquired echocardiographic clips rather than real-time ultrasound processing.} 

\subsection{Myocardial localization of Grad-CAM activations}
\label{subsec:gradcam_interpretability}

To assess whether the regions used by the model for prediction corresponded to anatomically relevant structures, an interpretability analysis was performed using Grad-CAM \cite{selvaraju2017gradcam} in the apical four-chamber (A4C) view. For each of the five external folds, the best control point selected during training was loaded, and Grad-CAM maps were generated on the test set corresponding to that fold.

The analysis was then restricted to patients who had access to the A4C view, at least one segment consistent with myocardial infarction visible on A4C, and access to the official myocardial mask from the HMQ dataset. \gs{The A2C view was excluded because no myocardial mask was available for this view in the dataset}. Due to this anatomical filtering, the number of cases evaluated was less than the total number of test patients in each fold, as summarized in Table~\ref{tab:gradcam_fold_cases}.

\begin{table}[!ht]
\caption{Cases included in the Grad-CAM analysis.}
\label{tab:gradcam_fold_cases}
\centering
\scriptsize
\setlength{\tabcolsep}{3pt}
\begin{tabular}{lccccc}
\hline
Fold & Test & Mask & A4C-MI & Pred. MI & FN \\
\hline
F1 & 33 & 16 & 9  & 8  & 1 \\
F2 & 33 & 24 & 17 & 17 & 0 \\
F3 & 32 & 24 & 17 & 16 & 1 \\
F4 & 31 & 24 & 15 & 12 & 3 \\
F5 & 31 & 19 & 12 & 9  & 3 \\
\hline
Total & 160 & 107 & 70 & 62 & 8 \\
\hline
\end{tabular}

\vspace{1mm}
{\scriptsize \textit{Mask}: Clips with A4C mask available. \textit{A4C-MI}: Clips with mask and MI visible on A4C.}
\end{table}

Let \(C\) be the normalized Grad-CAM map of an A4C clip, and let \(M\) be the corresponding binary myocardium mask in the same spatiotemporal domain, where \(M=1\) indicates myocardium and \(M=0\) represents the remaining image. To quantify the proportion of Grad-CAM activation localized within the myocardium, it was defined:

\begin{equation}
R_{myo} =
\frac{\sum CM}{\sum C}
\end{equation}
where \(R_{myo}\) represents the fraction of the total Grad-CAM activation that falls within the myocardial mask (all summations were performed over the temporal and spatial dimensions of the clip). To ease interpretation of this value, the relative area occupied by the myocardium was also computed:

\begin{equation}
A_{myo} = \frac{\sum M}{T H W}
\end{equation}

If the Grad-CAM activation were distributed uniformly at random, \(R_{myo}\) would be expected to be approximately equal to \(A_{myo}\). Therefore, myocardial enrichment was defined as:

\begin{equation}
E_{myo} =
\frac{R_{myo}}{A_{myo}}
\end{equation}

A value of \(E_{myo}=1\) is consistent with random activation, while 
$E_{myo} > 1$ indicate that the Grad-CAM activation is preferentially concentrated within the myocardium beyond what would be expected by chance.

\gs{Additionally, we computed the ratio between the mean Grad-CAM intensity inside and outside the myocardial mask:}

\begin{equation}
Q_{myo/bg} =
\frac{\sum CM / \sum M}
{\sum C(1-M) / \sum (1-M)}
\end{equation}

This metric assesses whether, on average, the Grad-CAM activation per pixel-frame is greater within the myocardium than in the surrounding image. 

Finally, we analyzed the regions of highest Grad-CAM intensity. Specifically, the 90th and 95th percentiles of the positive Grad-CAM values were computed, corresponding to the top 10\% and top 5\% most activated regions, respectively. We then measured the proportion of these high-activation regions that fell within the myocardial mask. These metrics are reported as \(Top10_{myo}\) and \(Top5_{myo}\).

Table~\ref{tab:gradcam_myo_localization} summarizes the Grad-CAM myocardial localization metrics. Values are reported as mean and standard deviation across the five test outer folds. For each metric, the average was first computed within each outer fold, followed by the mean and standard deviation across folds.

\begin{table}[!t]
\caption{Myocardial localization of Grad-CAM activations.}
\label{tab:gradcam_myo_localization}
\centering
\scriptsize
\setlength{\tabcolsep}{4pt}
\begin{tabular}{lc}
\hline
Metric & Mean \(\pm\) SD \\
\hline
\(R_{myo}\) & \(0.138 \pm 0.040\) \\
\(A_{myo}\) & \(0.042 \pm 0.001\) \\
\(E_{myo}\) & \(3.275 \pm 1.010\) \\
\(Q_{myo/bg}\) & \(3.759 \pm 1.373\) \\
\(Top10_{myo}\) & \(0.172 \pm 0.053\) \\
\(Top5_{myo}\) & \(0.189 \pm 0.063\) \\
\hline
\end{tabular}

\vspace{1mm}
{\scriptsize Values expressed as mean \(\pm\) SD across the five outer folds}
\end{table}

On average, the myocardium occupied only $A_{myo} = 0.042 \pm 0.001$ of the spatiotemporal map, while concentrating $R_{myo} = 0.138 \pm 0.040$ of the total Grad-CAM activation, resulting in a myocardial enrichment of $E_{myo} = $ \(3.275 \pm 1.010\),  indicating that the model activations were approximately 3.3 times more concentrated in the myocardium than expected for the relative size of the mask. Furthermore, the mean intensity of Grad-CAM within the myocardium was $Q_{myo/bg} = $\(3.759 \pm 1.373\) times greater than outside the mask.

A similar enrichment was observed when restricting the analysis to the highest-activation regions: $17.2\%$ ($Top10_{myo} = 0.172 \pm 0.053$) of the top 10\% and $18.9\%$ ($Top5_{myo} = 0.189 \pm 0.063$) of the top 5\% most intense activations fell within the myocardial mask, both substantially exceeding the $4.2\%$ expected by chance.

To evaluate whether the anatomical localization of Grad-CAM activations 
was associated with classification errors, Grad-CAM metrics were compared 
between true positives (MI cases correctly predicted as MI) and false 
negatives (MI cases incorrectly predicted as non-MI) within the A4C-MI 
subset. Results are reported as mean and standard deviation across cases 
and summarized in Table~\ref{tab:gradcam_tp_vs_fn}.

\begin{table}[!t]
\caption{Grad-CAM metrics for true positives and false negatives.}
\label{tab:gradcam_tp_vs_fn}
\centering
\scriptsize
\setlength{\tabcolsep}{4pt}
\begin{tabular}{lcc}
\hline
Metric & TP & FN \\
\hline
$n$                & 62 & 8 \\
$R_{myo}$          & $0.151 \pm 0.059$ & $0.076 \pm 0.049$ \\
$E_{myo}$          & $3.572 \pm 1.323$ & $1.898 \pm 0.918$ \\
$\bar{C}_{myo}$    & $0.115 \pm 0.050$ & $0.087 \pm 0.049$ \\
$\bar{C}_{bg}$     & $0.030 \pm 0.013$ & $0.054 \pm 0.045$ \\
$Q_{myo/bg}$       & $4.141 \pm 1.813$ & $2.021 \pm 1.059$ \\
$Top10_{myo}$      & $0.186 \pm 0.088$ & $0.102 \pm 0.067$ \\
$Top5_{myo}$       & $0.206 \pm 0.116$ & $0.122 \pm 0.095$ \\
\hline
\end{tabular}

\vspace{1mm}
{\scriptsize TP: correctly predicted MI cases. FN: false negatives. 
Values expressed as mean $\pm$ SD across cases.}
\end{table}

False negatives showed a marked reduction in all myocardial localization metrics. Myocardial enrichment decreased from $E_{myo} = 3.572 \pm 1.323$ in true positives to $E_{myo} = 1.898 \pm 0.918$ in false negatives, approaching the random reference value ($E_{myo} = 1$), which indicates that in misclassified cases the Grad-CAM activation was nearly as likely to fall outside the myocardium as inside it. Similarly, the fraction of activation localized within the myocardial mask decreased from $R_{myo} = 0.151 \pm 0.059$ in true positives to $R_{myo} = 0.076 \pm 0.049$ in false negatives, roughly half the value observed in correctly classified cases.

Regarding mean intensity, the myocardium-to-background ratio decreased from $Q_{myo/bg} = 4.141 \pm 1.813$ in true positives to $Q_{myo/bg} = 2.021 \pm 1.059$ in false negatives. Complementarily, the mean intensity outside the myocardium ($\bar{C}_{bg} = 0.054 \pm 0.045$) was higher in false negatives than in true positives ($\bar{C}_{bg} = 0.030 \pm 0.013$), suggesting that when the model failed to detect MI, the Grad-CAM activation tended to be less specific to the myocardial region and more distributed outside the mask.

\begin{figure}[htbp]
\centering
\begin{minipage}{0.48\textwidth}
    \centering
    \includegraphics[width=\linewidth]{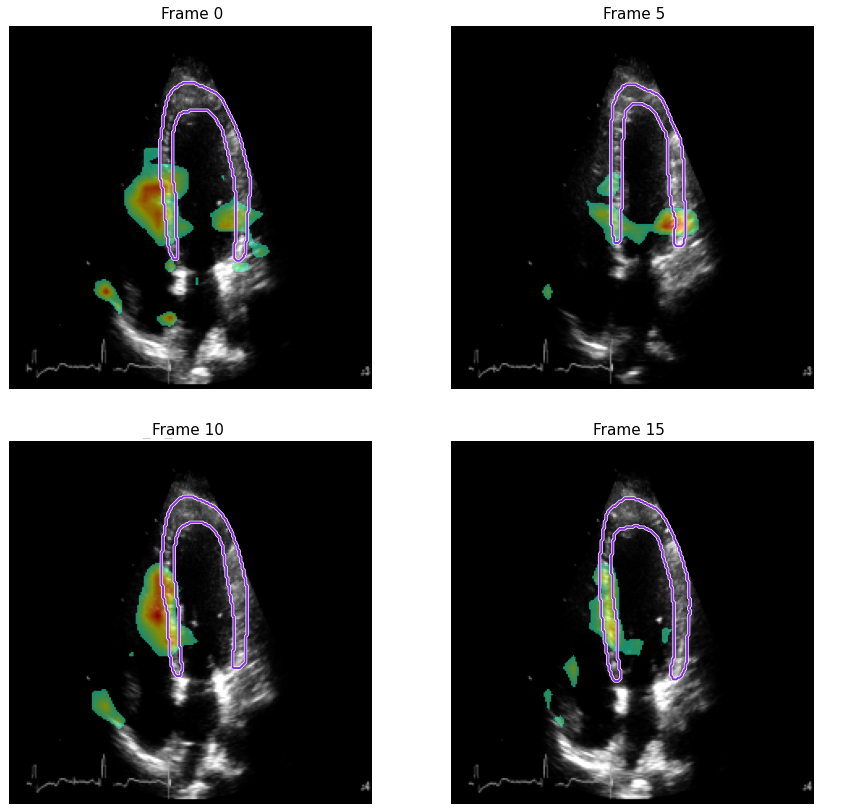}
    \textbf{(a) Correctly predicted MI case.}
\end{minipage}
\hfill
\begin{minipage}{0.48\textwidth}
    \centering
    \includegraphics[width=\linewidth]{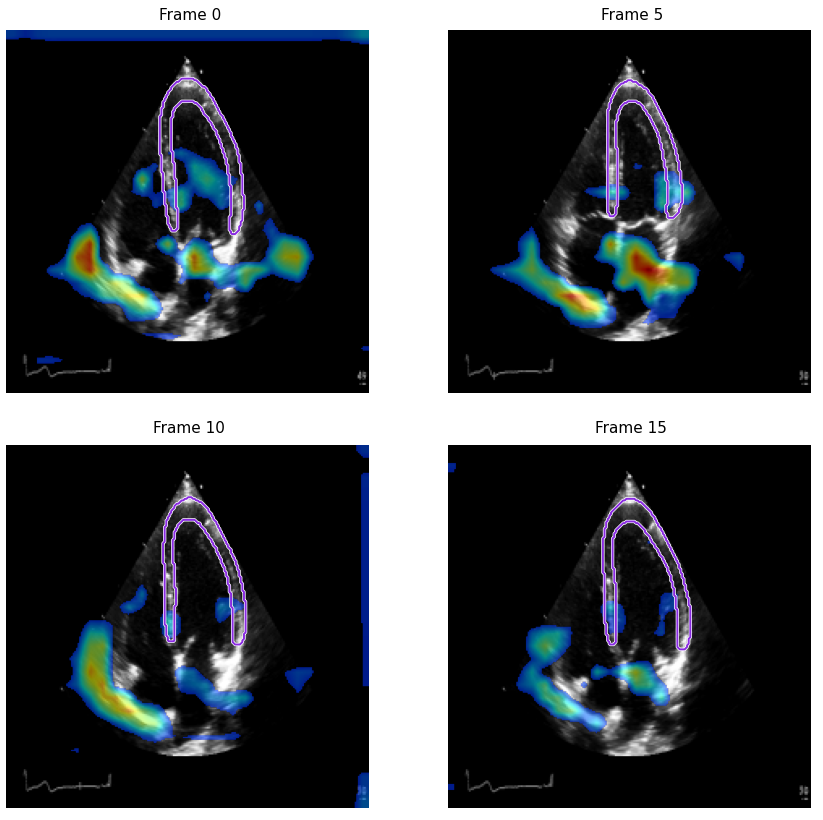}
    \textbf{(b) False negative.}
\end{minipage}
\caption{Qualitative Grad-CAM examples for the A4C view. Only the top 10\% of Grad-CAM activations are shown overlaid on echocardiographic frames, with contours indicating the official HMC-QU myocardial masks.}
\label{fig:gradcam_tp_fn}
\end{figure}

Figure~\ref{fig:gradcam_tp_fn} shows qualitative examples of a correctly 
predicted MI case and a false negative. In both cases, only the regions 
corresponding to the top 10\% of Grad-CAM activation are shown, 
superimposed on the echocardiographic frames together with the myocardial 
contour provided by the HMC-QU dataset. In the correctly classified case, 
the most activated regions show greater relative concentration over the 
myocardium, while in the false negative the activation appears less 
anatomically localized or partially shifted toward regions outside the 
myocardial boundary.

Taken together, these results show that Grad-CAM maps are not exclusively concentrated in the myocardium, but they do exhibit a preferential localization toward this anatomical region. The fact that the myocardium occupies only $4.2\%$ of the spatiotemporal map, but accounts for $13.8\%$ of Grad-CAM activation, supports the existence of an anatomical enrichment of activations. Furthermore, the reduction in myocardial enrichment in false negatives suggests that a lower localization of Grad-CAM over the myocardial region could be associated with some classification errors in the model.

\section{Conclusions}

A deep learning model for binary myocardial infarction detection from 
dual-view echocardiographic clips was proposed and evaluated on the 
public HMC-QU/HMC-QU-TAU dataset. The model integrates A2C and A4C views through intermediate fusion of spatiotemporal embeddings, enabling end-to-end 
inference without requiring explicit motion estimation or manual feature 
extraction.

The incorporation of temporal and multi-view information allowed the 
model to achieve competitive performance with respect to prior work on the 
HMC-QU/HMC-QU-TAU dataset. While the proposed model did not consistently outperform all existing methods on every individual metric, the R3D-18 configuration with $T=16$ frames showed the best overall balance among sensitivity, specificity, precision, F1-score, and ranking-based metrics across the evaluated models.

Grad-CAM analysis on the A4C view showed that model activations were 
preferentially localized within the myocardial region rather than 
distributed arbitrarily, and that this localization was weaker in 
misclassified cases, \die{suggesting a potential relationship between myocardial activation localization and classification errors that warrants further investigation.}

 \gs{The analysis was restricted to the A4C view, limiting the interpretation of these findings to this view. Extending the same evaluation to A2C view would provide a more comprehensive assessment of cross-view localization.}

Future work will explore anatomically-guided attention mechanisms, 
advanced multi-view fusion strategies, and regularization schemes that 
promote myocardially-localized activations. 
\die{The proposed model is intended for research purposes, not autonomous clinical diagnosis. External validation is required before considering its use as a clinical decision-support tool.}

\bibliographystyle{unsrt}
\bibliography{refs}

\end{document}